\documentclass[letterpaper, 10pt, conference]{ieeeconf}

\IEEEoverridecommandlockouts   
\newif\ifanon
\anonfalse

\usepackage{amsmath}
\usepackage{amssymb}
\usepackage{cite}

\usepackage{amsthm}
\usepackage{mathtools}
\usepackage[dvipsnames]{xcolor}
\usepackage{hyperref}
\usepackage{graphicx}
\usepackage{algorithm}
\usepackage{algorithmicx}
\usepackage{algpseudocode}
\usepackage{multirow}
\usepackage{upgreek}

\usepackage{siunitx}
\usepackage{array}
\usepackage[normalem]{ulem} 
\usepackage{bm}    
\usepackage{float} 
\usepackage{censor} 
\usepackage{balance}

\usepackage[compact]{titlesec} 
\titlespacing{\section}{0ex}{1ex}{1ex}
\titlespacing{\subsection}{0ex}{0ex}{0ex}
\titlespacing{\paragraph}{0ex}{0ex}{0ex}

\ifanon
  \newcommand{\robotname}{\censor{Dash}}
  \newcommand{\secondrobotname}{\censor{Apollo 2}}
  \hypersetup{pdfauthor={}, pdftitle={}, pdfsubject={}} 
\else
  \newcommand{\robotname}{Dash}
  \newcommand{\secondrobotname}{Apollo 2}
\fi

\begin{document}

\title{\LARGE \bf Dynamic Whole-Body Optimization for Humanoid Heavy Lifting: Real-Time Control and Dynamic Retargeting}

\ifanon
  \author{Anonymous Author(s)}
\else
  \author{Nicholas Adrian$^{1}$, Charles Khazoom$^{2}$, Shubham Singh$^{2}$, Steven Jens Jorgensen$^{2}$, Patrick M. Wensing$^{1}$
  \thanks{$^{1}$Department of Aerospace and Mechanical
  Engineering, University of Notre Dame, Notre Dame, IN, USA
  {\tt\small \{nadrian, pwensing\}@nd.edu}}
  \thanks{$^{2}$Apptronik Inc., Austin, TX, USA {\tt\small \{charleskhazoom, shubhamsingh, stevenjorgensen\}@apptronik.com}}%
  }
\fi

\maketitle
\thispagestyle{empty} 
\pagestyle{empty} 

\begin{abstract}
Dynamic manipulation of heavy payloads presents a significant challenge for humanoid robots. The large inertia of the object can substantially affect the robot's dynamics and makes it difficult to ensure stability while simultaneously satisfying physical constraints. Using a whole-body model rather than a reduced model during motion planning can greatly improve the solution, but this is difficult because of its high computational demands. 
In this work, we present a payload-aware extension to a whole-body model predictive control (MPC) pipeline that represents the manipulated object explicitly as a coupled second body rather than lumping the payload into the robot as added mass or treating it as an external disturbance.  We demonstrate the \robotname{} humanoid dynamically lifting a barbell equivalent to 29\% of the robot's mass using this framework at computation times suitable for real-time control. Explicit payload modeling separates a successful lift from failure while increasing per-solve computation by only 20\% relative to an approximate payload model.
We show the flexibility of the approach by demonstrating that the same payload-aware formulation can serve as a dynamic motion retargeter, producing whole-body motion from human demonstrations that involve a payload, with feasibility benefits beyond previous kinematics-only formulations.
\end{abstract}


\section{Introduction}

Controlling a high-degree-of-freedom (DoF) humanoid to perform highly dynamic,
whole-body manipulation of a heavy payload is challenging on several fronts. The inherent
instability of a bipedal structure constrains the feasible solution space, the
increased inertia of the payload alters the robot's dynamics, and the large
number of DoFs can make optimization computationally intensive.

Realizing a robot motion is traditionally a two-stage process with a higher-level component
generating a motion plan, and a lower-level component turning that plan into control commands.
Motion generation spans several families of techniques, from classical task-space, joint-space, and sampling-based planning \cite{orthey2023sampling}, to trajectory optimization \cite{wensing2023optimization}, and, more recently, learning-based methods built on reinforcement learning (RL) and motion imitation \cite{sleiman2026zest}. The lower-level spans a comparable range, from
PD and impedance control to whole-body inverse-dynamics or quadratic-program (QP)
controllers. This work develops methods for higher-level motion generation that can be used directly for model-predictive control (MPC) or to produce dynamically feasible references for motion-imitation pipelines (Fig.~\ref{fig:main-figure}).


{\setlength{\textfloatsep}{6pt}
\begin{figure}
    \centering
    \includegraphics[width=\columnwidth]{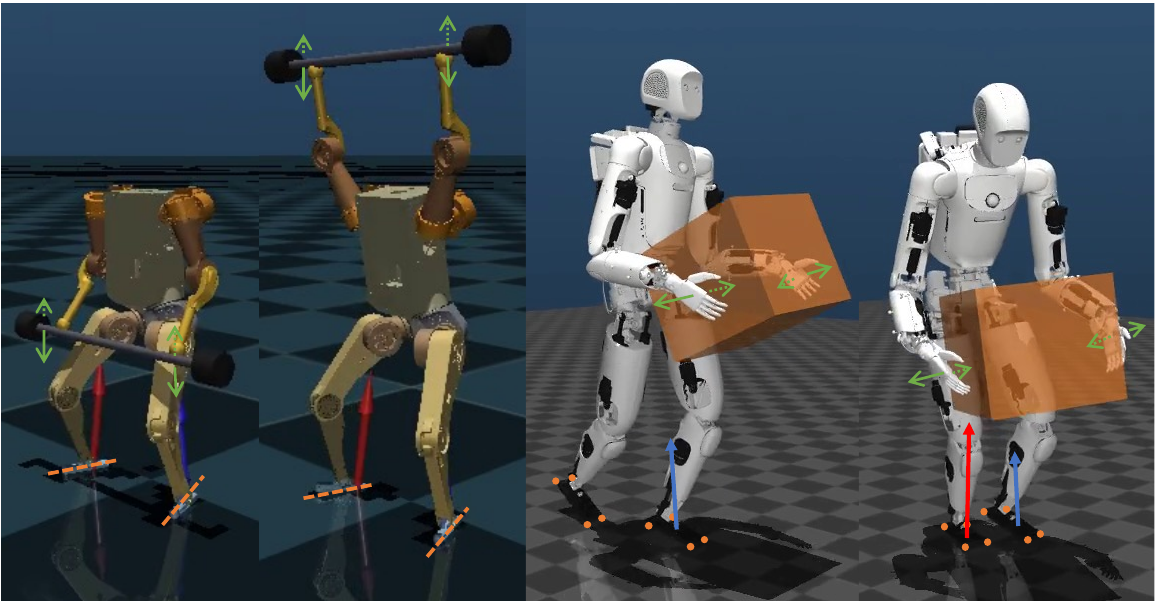}
    \vspace{-16pt}
    \caption{(left) The \robotname{} humanoid lifting a  10 kg barbell in simulation. (right) Motion retargeting for the \secondrobotname{} humanoid lifting a 5 kg payload. Superimposed arrows show the ground reaction forces at the feet and the manipulation forces at the hands, and the contact line/points under each foot are visualized.}
    \label{fig:main-figure}
\end{figure}


Over the past decade, faster solvers and computation have made online whole-body MPC increasingly viable \cite{wensing2023optimization}, exposing the system's dynamics and constraints directly to the designer. However, because the nonlinear whole-body problem remains expensive, much of this progress has instead focused on reduced-order models.
That compromise carries a hidden cost. Regardless of the motion-generation technique, a reduced-order plan lacks whole-body insight, which can result in infeasible motions \cite{carpentier2017learning} or limits what the downstream
optimization can achieve. 
Neglecting the payload during
planning imposes further limits on the controller's ability to maintain real-world
stability and satisfy physical constraints. 

Learning-based approaches offer an alternative route to payload-robust behavior, but they do not eliminate the underlying modeling challenge. Domain randomization can train a policy to tolerate a range of unsensed loads \cite{2025omniretarget}, while adaptation-based methods implicitly infer payload effects online via latent representations \cite{jeon2023learning}. More recent humanoid imitation-learning pipelines use retargeted human motion as dense references for learning whole-body skills \cite{sleiman2026zest}, making the quality and physical feasibility of those references consequential for downstream policy performance \cite{gmr2025}. For payload-carrying motions, a kinematically plausible retarget may still demand infeasible joint torques or reaction forces once the object dynamics are considered. Incorporating payload dynamics during retargeting therefore offers a complementary opportunity in that the reference motion can be adjusted to the coupled robot-payload dynamics before execution or before being used for policy learning.



We address these challenges by extending a previous rapid whole-body optimization framework to explicitly represent the payload as an independent dynamic body coupled to the robot through rigid grasp constraints. The extension includes closed-form analytical derivatives of the coupled contact dynamics and is exposed through a common optimization interface. Overall, our contribution is a backend-flexible formulation that supports both structure-exploiting forward-dynamics DDP for online MPC and sparse inverse-dynamics SQP, implemented with CasADi and OSQP, for dynamics-aware motion retargeting. 

We demonstrate this capability in two settings. First, we use the DDP backend for payload-aware whole-body MPC of a humanoid performing a dynamic barbell lift under contact, friction, torque, and self-collision constraints. To our knowledge, prior published work has neither demonstrated nor systematically characterized the effects of payload modeling in real-time-compatible whole-body MPC. An ablation shows that explicit payload modeling enables successful execution where payload-unaware and lumped-mass approximations fail, while adding only modest computational overhead and staying suitable for real-time control (about 50~ms per solve). Second, we use the sparse SQP backend for dynamics-aware retargeting of human loco-manipulation demonstrations, producing robot motions that preserve the intended interaction while accounting for payload-dependent contact-force feasibility.

\begin{figure*}[t]
\vspace{2mm}
\small
\begin{equation}\label{eqn:KKT}
\begin{bmatrix}
\bm{H}_1(\bm{q}_1) & \bm{0} & -\bm{J}_f^\top(\bm{q}_1) & -\bm{J}_{m1}^\top(\bm{q}_1)\\
\bm{0} & \bm{H}_2(\bm{q}_2) & \bm{0} & \bm{J}_{m2}^\top(\bm{q}_1,\bm{q}_2)\\
\bm{J}_f(\bm{q}_1) & \bm{0} & \bm{0} & \bm{0}\\
\bm{J}_{m1}(\bm{q}_1) & -\bm{J}_{m2}(\bm{q}_1,\bm{q}_2) & \bm{0} & \bm{0}
\end{bmatrix}
\begin{bmatrix}
\ddot{\bm{q}}_1\\[2pt] \ddot{\bm{q}}_2\\[2pt] \bm{\lambda}_f\\[2pt] \bm{\lambda}_m
\end{bmatrix}
=
\begin{bmatrix}
\bm{S}^\top\bm{\tau} - \bm{c}_1(\bm{q}_1,\dot{\bm{q}}_1)\\[2pt]
-\bm{c}_2(\bm{q}_2,\dot{\bm{q}}_2)\\[2pt]
-\dot{\bm{J}}_f(\bm{q}_1)\,\dot{\bm{q}}_1\\[2pt]
-\dot{\bm{J}}_{m1}(\bm{q}_1)\,\dot{\bm{q}}_1 + \dot{\bm{J}}_{m2}(\bm{q}_1,\bm{q}_2)\,\dot{\bm{q}}_2
\end{bmatrix}
\end{equation}
\end{figure*}

\section{Related Work}

Prior work relevant to this paper can be organized around two questions: how much of the robot’s whole-body dynamics enter motion generation, and how the manipulated payload is represented. We first review optimization-based planning and control for legged robots and then discuss optimization-based loco-manipulation and learning-based approaches for payload handling and motion retargeting.

\subsection{Whole-Body Optimization for Legged Robots}

Early MPC approaches reduced computational demands by planning with simplified dynamics and using a whole-body controller (WBC) to execute the resulting trajectory. Common choices include centroidal, kinodynamic, and single-rigid-body models. Sleiman et al.~\cite{sleiman2021unified}, for example, combined kinodynamic MPC at $70$~Hz with hierarchical QP control at $400$~Hz on ANYmal~\cite{hutter2016anymal}, while Li and Nguyen~\cite{li2023multi} used a single-rigid-body model with explicit external forces for dynamic loco-manipulation.

The past decade has shown broad progress toward instead employing the whole-body dynamic model more broadly across the  horizon. 
Koenemann et
al.~\cite{koenemann2015whole} demonstrated whole-body DDP-based MPC on HRP-2, followed by related advances~\cite{neunert2018whole} reaching $190$~Hz on HyQ and ANYmal.
Khazoom et al.~\cite{khazoom2024tailoring} reached $90$~Hz real-time MPC on the MIT Humanoid with an SQP solver and walked at $1.1$~m/s. Their approach relaxed the dynamics constraints along the tail of the trajectory by only considering the floating-base rows of the dynamics. Dantec et al.~\cite{dantec2022whole} achieved $15$~ms iterations on Talos, and
inverse-dynamics MPC reduced computation through nullspace
resolution~\cite{mastalli2023inverse}. 
This line of work represents the state of the art in whole-body MPC, but published demonstrations have focused primarily on locomotion. Our method extends it to dynamic manipulation of a heavy payload by coupling the object directly into the dynamics.


\subsection{Optimization-Based Loco-Manipulation}
Beyond locomotion, several works plan whole-body manipulation of objects. QP-based
multi-objective controllers model coupled robot-object dynamics for multi-contact
tasks~\cite{vaillant2016multi,bouyarmane2018quadratic} with related formulations pursued for human-robot interaction \cite{rapetti2023control}. We adopt a similar multi-body formulation. Unlike prior work, which resolves the coupled dynamics at the instantaneous QP level, we do so over a horizon within an MPC.
Other
humanoid systems generate loco-manipulation motions through
contact-posture planning for pushing large, heavy objects~\cite{murooka2015whole}, or by
finding plans quickly within a locomotion-constrained
manifold~\cite{jorgensen2020finding}. These largely rely on reduced-order or quasi-static 
reasoning about the object, whereas we carry the payload's full dynamics into a real-time
whole-body plan.

\subsection{Learning and Motion Retargeting with Payloads}
A parallel and fast-growing body of work learns humanoid loco-manipulation.
FALCON treats payloads as unknown external forces at the end-effector, which
a dual-agent policy learns to compensate for implicitly~\cite{zhang2025falcon}.
ResMimic refines a pretrained motion-tracking policy with a residual policy
for object interaction, demonstrating a $4.5$~kg box and $4.5$--$5.5$~kg
chairs on a real Unitree G1~\cite{zhao2025resmimic}. Sumo steers a pretrained
whole-body policy with test-time sampling-based MPC and pushes objects up to
a $16.5$~kg chair on a simulated G1, using a locomotion-only policy with arm
targets overridden by the planner~\cite{zhang2026sumo}. DynaRetarget refines
IK retargets into dynamically feasible trajectories via sampling-based
trajectory optimization and generalizes a single motion across a
$0.1$--$8$~kg mass sweep~\cite{dhedin2026dynaretarget}.

Unlike these methods, our approach encodes the payload explicitly in the
whole-body dynamics. This allows us to be more time efficient compared to a sampling-based method (20 s planning for every second of motion in \cite{dhedin2026dynaretarget}) and also data efficient compared to learning-based methods. We also operate at a
comparatively heavy payload relative to the robot's mass: a $10$~kg barbell that is
$29\%$ of the $34$~kg humanoid, heavier in both absolute and relative
terms than the loads in ResMimic and DynaRetarget. Sumo's G1 chair-push
reaches a nominally higher relative mass for a pushing (rather than lifting) task.

\section{Method}
\label{sec:method}

\newcommand{\q}{\bm{q}}
\newcommand{\qd}{\dot{\q}}


Our controller is built on the optimal control formulation in \cite{li2024cafe}, which supports 
the use of a whole-body model over the entire horizon or employing simplified models in the 
tail of the horizon.
In this work, we plan with the whole-body model rather than
exploiting cascaded models, and we extend the framework so that the manipulated
payload enters the plan as its own dynamic body.

\subsection{Problem Formulation}
The multi-phase structure lets each phase adopt its own model and contact configuration
while sharing a consistent cost and constraint description. The optimization problem is
\begin{subequations}\label{eqn:PROBLEM}
\begin{align}
\min_{\bm{u}^{[\cdot]}(\cdot)} \quad
    & \sum_{i=1}^{n} \int_{t_0^{[i]}}^{t_f^{[i]}}
    \ell^{[i]}\!\big(\bm{x}^{[i]}(t), \bm{u}^{[i]}(t), t\big)\, dt
    + \phi^{[i]}\!\big(\bm{x}^{[i]}(t_f^{[i]}), t_f^{[i]}\big) \\
\text{s.t.}\quad
    & \dot{\bm{x}}^{[i]}(t) =
    \bm{f}^{[i]}\!\big(\bm{x}^{[i]}(t), \bm{u}^{[i]}(t)\big)
    \label{eqn:PROBLEM-DYNAMICS} \\
    & \bm{g}^{[i]}\!\big(\bm{x}^{[i]}(t), \bm{u}^{[i]}(t)\big) \ge \bm{0}
    \label{eqn:PROBLEM-INEQUALITY} \\
    & \bm{h}_f^{[i]}\!\big(\bm{x}^{[i]}(t_f^{[i]})\big) = \bm{0}
    \label{eqn:PROBLEM-EQUALITY} \\
    & \bm{x}^{[i+1]}(t_0^{[i+1]}) =
    \bm{P}^{[i]}\!\big(\bm{x}^{[i]}(t_f^{[i]})\big)
    \label{eqn:PROBLEM-TRANSITION}
\end{align}
\end{subequations}
where $i$ is the phase index, $\bm{x}^{[i]}$ the state, $\bm{u}^{[i]}$ the control,
$t_0^{[i]}$ and $t_f^{[i]}$ the start and end times of phase $i$, $\ell^{[i]}$ the
running cost, and $\phi^{[i]}$ the terminal cost. Equation~\eqref{eqn:PROBLEM-DYNAMICS}
is the phase dynamics, \eqref{eqn:PROBLEM-INEQUALITY} collects the path inequality
constraints, \eqref{eqn:PROBLEM-EQUALITY} the phase-boundary equality constraints, and
\eqref{eqn:PROBLEM-TRANSITION} the inter-phase transition (reset) map. The continuous dynamics \eqref{eqn:PROBLEM-DYNAMICS} and constraints \eqref{eqn:PROBLEM-INEQUALITY} are discretized for optimization \cite{li2024cafe}.

\subsection{Coupled Robot--Payload Dynamics}
Prior work has considered a single floating-base system in \eqref{eqn:PROBLEM-DYNAMICS}.
By contrast, we consider a compound model that includes both a whole-body floating-base model of the humanoid robot and a single rigid-body model of the payload with its own floating-base joint. The robot
interacts with it through rigid contact constraints at the hand end-effectors. The
generalized coordinate is $\q = [\, \q_1\ \ \q_2\, ]^\top$, where
$\q_1 \in \mathbb{R}^{6 + n_j}$ is the robot configuration (floating base plus $n_j$
actuated joints) and $\q_2 \in \mathbb{R}^{6}$ gives the payload pose. The control input
is the joint-torque vector $\bm{\tau} \in \mathbb{R}^{n_j}$.

The coupled robot--payload dynamics is described by solving the KKT system
in~\eqref{eqn:KKT}, which incorporates the ground reaction forces (GRFs) at the feet
$\bm{\lambda}_f$, the manipulation forces at the hands $\bm{\lambda}_m$ (green forces with reaction shown in Fig.~\ref{fig:main-figure}), and the no-slip
contact constraints between the hands and the payload. 
Here, $\bm{H}_1$ and $\bm{H}_2$ are the inertia matrices of the robot and payload,
$\bm{S}$ is the actuation selection matrix, and $\bm{c}_1, \bm{c}_2$ collect the Coriolis,
centrifugal, and gravitational terms. $\bm{J}_f$ is the feet contact Jacobian and
$\bm{J}_{mi}$ the manipulation Jacobian of system $i$; each stacks a left and a right
component for a bimanual grasp. A payload-unaware or lumped-mass model, by contrast,  drops the payload row and column and replaces the true grasp coupling with either nothing or a fixed mass rigidly attached to the hands.



\renewcommand{\v}{\bm{v}}
\renewcommand{\a}{\bm{a}}
\newcommand{\Tform}[2]{{}^{#1} \bm{T}_{#2}}
\newcommand{\vrel}{\v_{\mathrm{rel}}}
\newcommand{\arel}{\a_{\mathrm{rel}}}

\newcommand{\Ad}[2]{{}^1 \bm{X}_2}
\renewcommand{\J}{\bm{J}}

\subsection{Grasp Constraints and Analytical Derivatives}
\label{sec:grasp-constraints}
Each hand--payload coupling is assumed a rigid contact with force-closure between a hand frame $\mathcal{F}_1$ and a payload
frame $\mathcal{F}_2$, with $\Tform{1}{2} \in SE(3)$ the relative placement. The manipulation Jacobians $\J_{m1}$ and $\J_{m2}$ in~\eqref{eqn:KKT}
give the spatial velocities of the hand and payload contact frames, both resolved in the hand
frame $\mathcal{F}_1$; $\J_{m2} = \Ad{1}{2} \J_2$ is the payload-frame
Jacobian $\J_2$ mapped into $\mathcal{F}_1$ by the adjoint $\Ad{1}{2} = \mathrm{Ad}_{\Tform{1}{2}}$. Then, the
relative velocity is
\begin{equation}\label{eqn:vrel}
  \vrel = \v_1 - \Ad{1}{2} \v_2 
    = \J_{m1}(\q_1)\,\qd_1 - \J_{m2}(\q_1,\q_2)\,\qd_2
    = \J_m\, \qd,
\end{equation}
where $\v_1$ and $\v_2$ are the hand- and payload-frame spatial velocities and  $\J_m = [\,\J_{m1}\ \ {-\J_{m2}}\,]$. A rigid grasp requires
$\vrel = \bm{a}_{\mathrm{rel}} = \bm{0}$; the last block-row of~\eqref{eqn:KKT} imposes this acceleration constraint across all such contacts. A 6D contact constrains all six rows
of~\eqref{eqn:vrel} and a full wrench $[\, \bm{f}^\top\ \bm{n}^\top\,]^\top$, whereas a
3D point contact keeps only the top three (linear) rows and the Cartesian force $\bm{f}$. 

The manipulation force enters the coupling blocks of~\eqref{eqn:KKT} as the generalized force
$\bm{\tau}_c = \J_m^\top \bm{\lambda}_m$, i.e.\ $+\J_{m1}^\top\bm{\lambda}_m$ on the robot
and $-\J_{m2}^\top\bm{\lambda}_m$ on the payload. Its closed-form derivative decomposes into the joint kinematic Hessians and a term from the configuration
dependence of $\Tform{1}{2}$,
\begin{equation}\label{eqn:dtauc}
  \frac{\partial \bm{\tau}_c}{\partial \q}
  = \underbrace{\frac{\partial \J_{m1}^\top}{\partial \q_1}\,\bm{\lambda}_m
    - \frac{\partial \J_2^\top}{\partial \q_2}\,
      \Ad{1}{2}^\top \bm{\lambda}_m}_{\text{kinematic Hessian terms}}
    \;-\;
    \underbrace{\J_{m2}^\top\,
      \mathrm{icrf}(\bm{\lambda}_m)\, \J_m}_{\Tform{1}{2}\ \text{dependence}} ,
\end{equation}
where $\mathrm{icrf}(\bm{\lambda}_m)\,\v = \v \times^{\!*} \bm{\lambda}_m$ is the motion-force cross-product \cite{featherstone2008rigid}. The kinematic-Hessian terms are supplied directly by the analytic
inverse-dynamics derivatives with $\bm{\lambda}_m$ applied as external forces at the
contact frames via \cite{carpentier2019pinocchio}. 

The kinematic constraint derivatives of quantities in \eqref{eqn:KKT} are also required.
Time-differentiating~\eqref{eqn:vrel} and rearranging: 
\[
\bm{a}_{\mathrm{rel}} := \frac{\rm d}{{\rm d} t} \vrel =  \a_1 - \Ad{1}{2} \, \a_2 - \v_1 \times \vrel = \J_m\ddot{\q} + \dot{\J}_m\qd
\]
so that $\partial\arel /\partial\ddot{\q} = \J_m$ and
\begin{equation}\label{eqn:arel}
\begin{aligned}
  \frac{\partial \arel}{\partial \q}
  = {} & \underbrace{\frac{\partial \a_1}{\partial \q}
      - \Ad{1}{2}\frac{\partial \a_2}{\partial \q}}_{\text{frame acceleration derivatives}} \underbrace{- [\Ad{1}{2}\a_2]_\times \J_m}_{\Tform{1}{2}\ \text{dependence}} \\
  & + \underbrace{[\vrel]_\times\frac{\partial \v_1}{\partial \q}
      - [\v_1]_\times\frac{\partial \vrel}{\partial \q}
      }_{\text{spatial cross-product terms}} ,
\end{aligned}
\end{equation}
where the frame acceleration derivatives come from \cite{carpentier2019pinocchio} and
\begin{align}
\frac{\partial \vrel}{\partial \q} = \frac{\partial \v_1}{\partial \q} - \Ad{1}{2} \frac{\partial \v_2}{\partial \q} - [ \Ad{1}{2} \, \v_2]_\times \J_m
\end{align}
with $\a_1$ and $\a_2$ frame spatial accelerations and $[\,\cdot\,]_\times$ the spatial motion cross-product matrix.
$\partial\bm{a}_{\mathrm{rel}}/\partial\qd$ follows similarly. The 3D contact reuses
each 6D expression via its top three rows, padding the force to $[\, \bm{f}^\top\ \bm{0}^\top\,]^\top$. Verification of these derivatives was carried out using the complex-step method.

\subsection{Closed-form Limits for Line Contacts} 
The contact for each foot is modeled as a line contact along its local $x$-axis, so its contact wrench is $\bm{\lambda}_f^\ast = [\, f^x, f^y, f^z, \uptau^y, \uptau^z \,] \in \mathbb{R}^5$,
excluding the roll moment $\uptau^x$. 
In the case of friction pyramids at the corners of a rectangular foot, there exists closed-form constraints (11 linear inequalities) for the wrench cone \cite{caron2015stability}. The line contact considered herein is a degenerate case wherein the original constraints can be simplified. Dropping the $\uptau^x$ constraints and simplifying the limits based on known dimensions results in a compact set of inequalities for the line contacts:
\begin{subequations}\label{eqn:GRF}
\begin{align}
& |f^x| \le \mu f^z, \quad |f^y| \le \mu f^z \label{eqn:GRF-fric}\\
& f^z \geq 0 \label{eqn:GRF-uni}\\
& |\uptau^y| \le X f^z \label{eqn:GRF-cop}\\
& \uptau_{\min} \le \uptau^z \le \uptau_{\max} \label{eqn:GRF-yaw}\\
& \uptau_{\min} := -\mu X f^z + |X f^y - \mu \uptau^y| \label{eqn:GRF-taumin}\\
& \uptau_{\max} := +\mu X f^z - |X f^y + \mu \uptau^y| \label{eqn:GRF-taumax}
\end{align}
\end{subequations}
where $X$ is the half-length of the foot and $\mu$ the Coulomb friction coefficient.
Constraint~\eqref{eqn:GRF-fric} is the linearized Coulomb friction cone on the linear
force, \eqref{eqn:GRF-uni} enforces unilaterality, \eqref{eqn:GRF-cop} keeps the center
of pressure within the support, and \eqref{eqn:GRF-yaw}, with the yaw-moment limits
defined in \eqref{eqn:GRF-taumin} and \eqref{eqn:GRF-taumax}, bounds the admissible yaw
moment. While closed form limits exist when modeling friction cones \cite{li2022geometric} (instead of pyramids), the present approximation retains linear wrench constraints.

\subsection{Solvers}
We solve the underlying nonlinear trajectory optimization with a flexible set of back end solvers. For MPC, we employ a Multiple-Shooting
Differential Dynamic Programming (MS-DDP) solver~\cite{li2024cafe} that structurally exploits the temporal sparsity of the problem to achieve computational cost linear in the horizon length. The solver employs a variety of methods to handle constraints via relaxed-barrier and Augmented Lagrangian methods. For our retargeting results, we incorporate this formulation into the solution architecture of \cite{khazoom2024tailoring}, which offers advantages for richer contact setups with over-constrained contacts (e.g., for considering point contacts at the feet during heel-to-toe motions). With this solver, the forward dynamics constraints can further be relaxed to inverse dynamics constraints, forgoing the contact acceleration constraints in the KKT system in favor of direct position/velocity constraints at contact \cite{khazoom2024tailoring}.



\section{Dynamic Lifting MPC with Payload Modeling}
\label{sec:dynamic-lifting}

\begin{figure}
\vspace{2mm}
\centering
\includegraphics[width=\columnwidth]{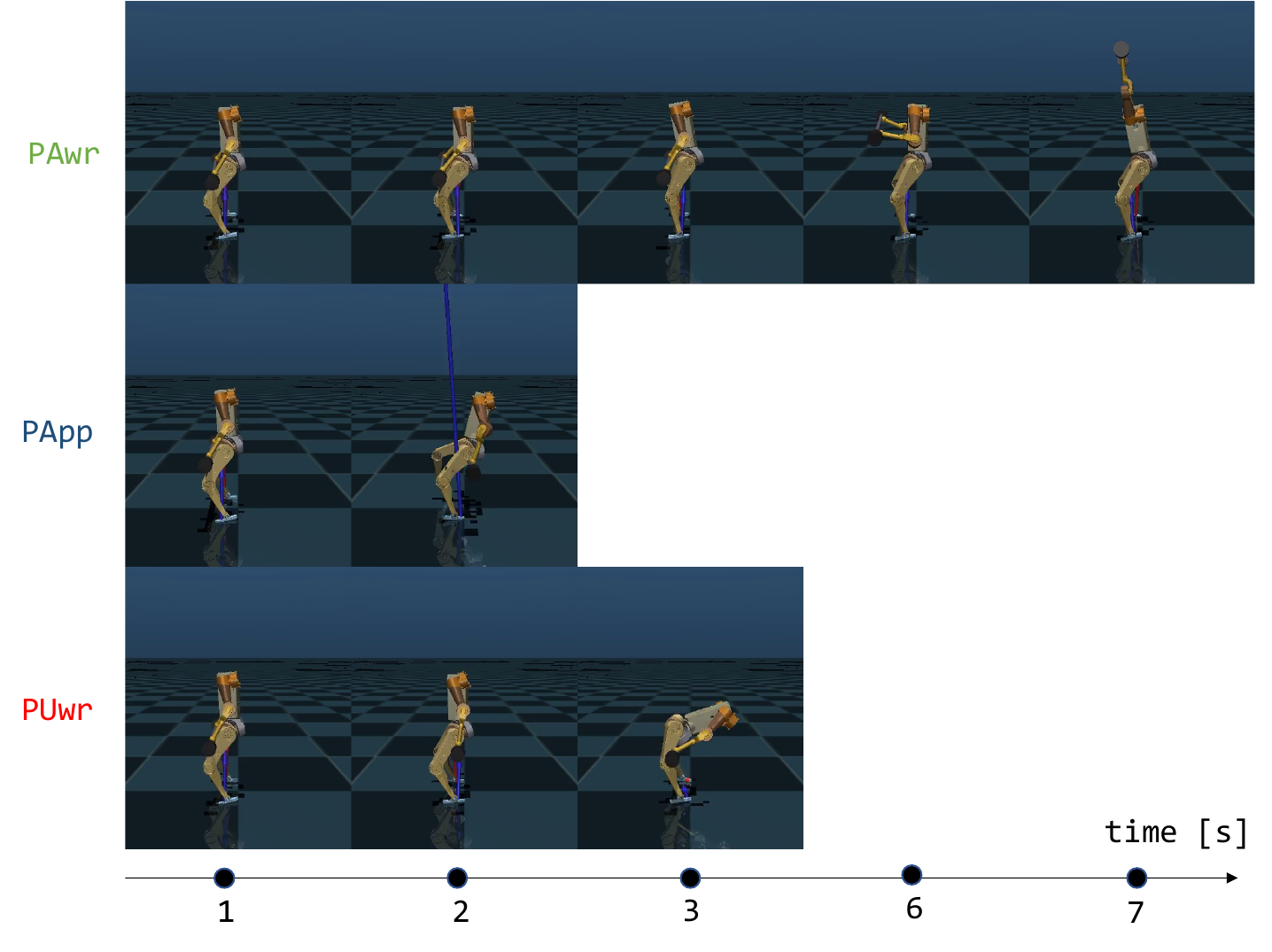}
\vspace{-20pt}
\caption{Qualitative comparison of barbell lifting on \robotname{}, shown at
$t = 1, 2, 3, 6, 7$~s. \textbf{Top:} PAwr (payload-aware) successfully lifts
the barbell overhead while maintaining balance throughout the motion.
\textbf{Middle:} PApp (payload-approximate) loses balance and falls shortly after $t=2$~s.
\textbf{Bottom:} PUwr (payload-unaware) loses balance and falls shortly around $t=3$~s. Only
the payload-aware controller sustains stability under the full lifting
motion. The simulation is done using MuJoCo while the MPC uses a Pinocchio dynamics engine backend.}
\label{fig:dl-grid}
\end{figure}

We first apply the coupled multi-object formulation to heavy-barbell lifting with MPC. To isolate the effect of payload modeling, we compare three controller variants that are identical except for how the payload is represented in the MPC’s internal model:
\begin{itemize}
    \item \textbf{PAwr} (payload-aware) i.e., our method: the MPC plans over the robot and the
    $10$~kg barbell as an explicit second floating body grasped at the hands.
    \item \textbf{PApp} (payload-approximate): the barbell is lumped as $5$~kg of added mass
    on each hand link ($10$~kg total), with no separate barbell dynamics.
    \item \textbf{PUwr} (payload-unaware): the barbell is absent from the planning model
    entirely.
\end{itemize}
Crucially, the simulation environment (Fig.~\ref{fig:dl-grid}) is identical across all three: the robot always lifts
the same $10$~kg barbell regardless of the model adopted for control.

\subsection{Experiment Setup}
\label{sec:dl-setup}

\paragraph{Multi-model system}
The platform is the \robotname{} humanoid, an $18$-DoF biped ($5$ joints per leg,
$4$ per arm) on a $6$-DoF floating base, with a total mass of $34$~kg. The barbell is coupled to the hands by a pair of
$3$-DoF grasp constraints. The payload is thus $29\%$ of the robot's
own mass and imposes a large, continually shifting moment about the feet as it is raised.
The PAwr controller plans over the full coupled 30-DoF two-body system (total mass
$\approx 44$~kg), whereas PApp and PUwr plan over $18$-DoF robot-only approximations.

\begin{figure*}[t]
    \vspace{2mm}
    \centering

    \includegraphics[width=.9 \textwidth]{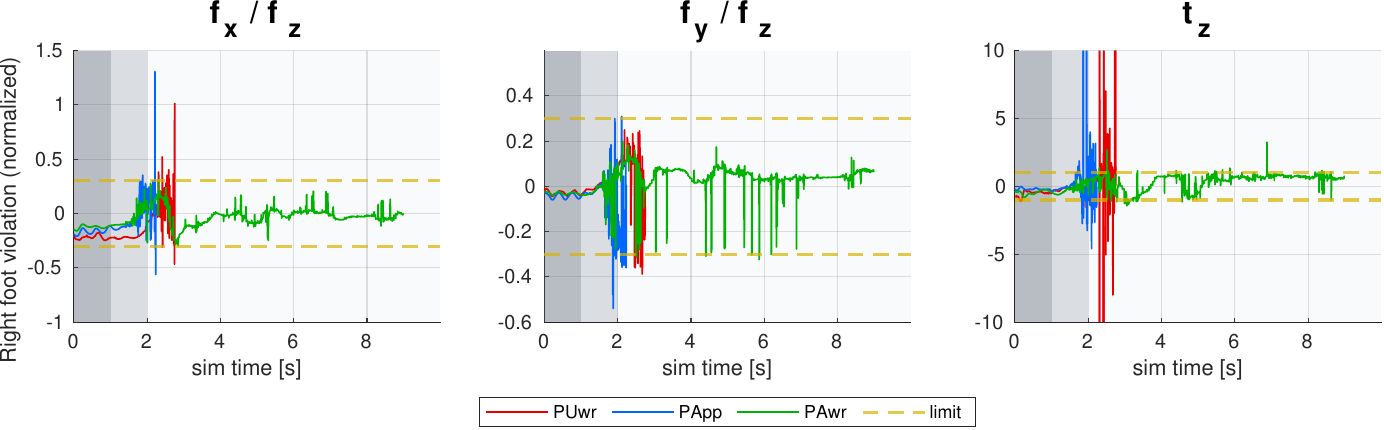}
    \caption{Ground-reaction wrench-cone violations for the right
    foot. Columns show the tangential force ratios $f_x/f_z$, $f_y/f_z$ and the normalized
    yaw torque $t_z$. Each quantity is scaled so its cone bound is a horizontal dashed line:
    $\pm\mu$ ($\mu = 0.3$) for the force ratios and $\pm1$ for the normalized yaw torque. Values outside the dashed lines violate the
    friction/wrench cone. The dark gray coincides with the PD control duration and the light gray represents the transition from PD to pure MPC control. PUwr (red) and PApp (blue) leave the cone shortly after MPC
    handover and their runs terminate ($\approx 3.2$--$3.7$~s); PAwr (green) stays inside it
    through the full hold.}
    \label{fig:dl-grf}
\end{figure*}

\paragraph{Controller}
All three variants run MPC with the same solver \cite{li2024cafe}, reference trajectory, cost, and
constraint settings (Table~\ref{tab:dl-params}).  
The solver
enforces the friction-cone, joint, torque, and self-collision limits. The resulting plan is tracked by a whole-body QP controller (VWBC \cite{li2024cafe}) running
asynchronously against a MuJoCo simulation \cite{todorov2012mujoco} targeting real-time simulation with 2 ms timesteps. 
The simulation invokes the MPC solver at a fixed 40 ms interval and does not block waiting for it to return. If a solve is still in progress when the next call is due, that call is skipped, and the solver is invoked again at the following 40 ms tick.
\begin{table}[t]
\centering
\caption{solver parameters. All values are shared by the three
payload-awareness variants, which differ only in the payload model the MPC plans over.}
\label{tab:dl-params}
\begin{tabular}{ll}
\hline
\multicolumn{2}{l}{\textit{MPC}} \\
\hline
Whole-body horizon          & $0.4$~s ($40$ knots at $10$~ms) \\
MPC control interval ($\Delta t_\mathrm{mpc}$) & $40$~ms \\
Whole-body controller       & VWBC QP \\
\hline
\multicolumn{2}{l}{\textit{HS-DDP solver}} \\
\hline
Structure                   & multiple-shooting DDP \\
Constraint handling         & AL (eq.) + relaxed barrier (ineq.) \\
max DDP iterations / solve      & $6$ \\
max AL iterations / solve       & $1$ \\
Line-search factor $\alpha$ & $0.5$ \\
\hline
\end{tabular}
\end{table}

\paragraph{Protocol}
Each trial runs for $9$~s. For the first $1$~s the robot holds its initial pose under a
joint-space PD controller. Control is then handed over across a
$1$\,s linear PD$\rightarrow$MPC torque blend, after which the remaining $\approx 7$\,s are
pure MPC-controlled lifting and overhead hold. In subsequent results figures, three time-phase
bands (darkest to lightest) mark the PD, blend, and MPC phases, and each strategy's trace is
drawn in a fixed color: \textbf{PUwr} red, \textbf{PApp} blue, \textbf{PAwr} green.

Simulations were run on a ThinkPad P16 Gen 2 laptop with an Intel Core i9-13950HX CPU (24 cores) and 32 GB RAM, running Ubuntu 22.04.5 LTS.

\subsection{Results}
\label{sec:dl-results}

Across every metric, the two under-modeled setups (PApp and PUwr) track the payload-aware one during the
PD and blend phases, then diverge sharply once the MPC assumes control and the full load is
engaged. PUwr and PApp lose contact stability and fall within roughly $1$~s of handover
(their traces terminate near $3.2$--$3.7$~s), whereas PAwr completes the lift and holds (Fig.~\ref{fig:dl-grid}).

\paragraph{Payload-aware planning keeps foot forces in the friction cone}
Figure~\ref{fig:dl-grf} shows the realized foot-contact wrench, normalized so the wrench-cone
bound is a constant horizontal line. Under PUwr and PApp the tangential forces and yaw torque
are driven past the cone bounds within a fraction of a second of handover, the feet slip, and
the runs end. PAwr keeps both feet inside the cone throughout the $7$~s hold. Modeling the barbell lets the
controller anticipate the forward-pitching moment and shape the ground reaction accordingly,
whereas the approximation (PApp) misses the barbell's off-hand inertia and
fails almost as early as the fully unaware controller.



\paragraph{Payload awareness respects the joint-torque limits}
Figure~\ref{fig:dl-torque} plots the maximum joint torque that was applied on the MuJoCo simulation over all joints
normalized by its limit ($\pm1$). The applied torque consists of contributions from the whole-body QP controller and a PD tracking component. We do not impose saturation limit in the simulation. When the load engages near $3\,$s, PUwr and PApp spike beyond the torque limit as tracking error diverges under the unaccounted payload, driving the applied actuator torque beyond what the whole-body controller commands. This is evidence that a controller which models the payload commands
feasible efforts rather than discovering the deficit at runtime.

{\setlength{\textfloatsep}{6pt}
\begin{figure}[t]
    \centering
    \includegraphics[width=\columnwidth]{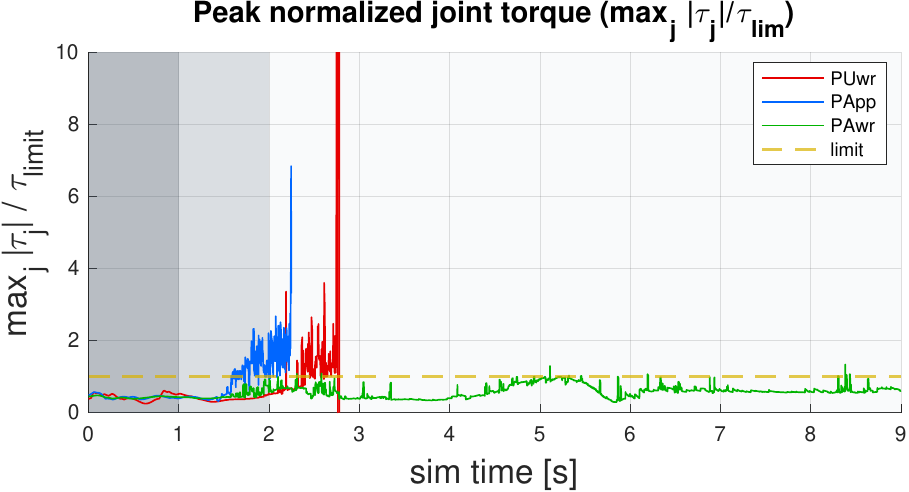}
    \vspace{-12pt}
    \caption{Peak normalized joint torque over time: at each instant, the maximum over all
      joints of $|\tau_j|/\tau_{\mathrm{limit}}$, so a single line summarizes each strategy.
      The dashed line at $1$ marks the torque limit. As the load engages near $3$~s, PUwr
      (red) and PApp (blue) spike beyond the limit, while PAwr (green)
      stays largely feasible through the hold.}
    \label{fig:dl-torque}
\end{figure}

\paragraph{Payload awareness is affordable at runtime}
Figure~\ref{fig:dl-time} shows per-solve wall-clock time. Despite planning over a larger 30-DoF two-body model, PAwr solves in $\approx 54$~ms at steady state, only about 20\% more than the $24$-DoF PApp ($\approx 45$~ms) and 30\% more than PUwr ($\approx 41$~ms) over the window in which those models survive. 
The PAwr run skipped 21.9\% of the MPC calls with on average 51.2 ms between new solutions. 
The PAwr overhead is modest and keeps the solver within the solve rates needed for stable real-time control, so payload awareness comes at a small, bounded compute cost. It is also exactly what separates the successful lift from the two failures. PUwr and PApp do not fall because they solve too slowly; they fall because their model omits the payload (PUwr) or only approximates it (PApp).
  
\begin{figure}[t]
    \vspace{2mm}
    \centering
    \includegraphics[width= \columnwidth]{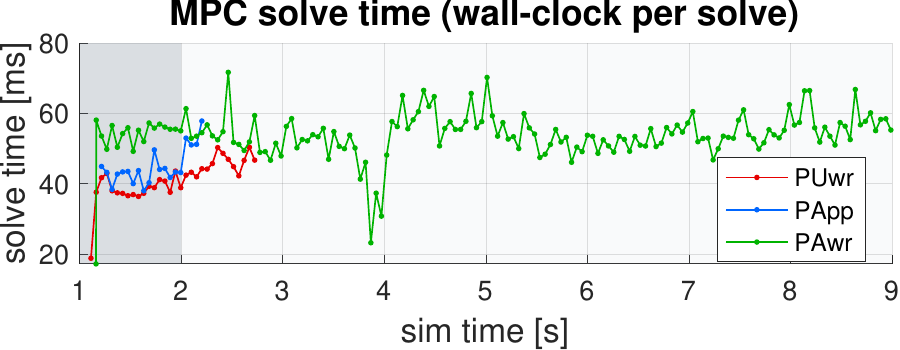}
    \caption{Per-solve MPC wall-clock time. Over the steady-state window the mean ± standard deviation is 41.3 ± 5.8 ms for PUwr (red), 44.9 ± 5.1 ms for PApp (blue), and 53.9 ± 6.6 ms for PAwr (green).}
    \label{fig:dl-time}
\end{figure}

%

\section{Motion Retargeting for Whole-Body Lifting}
\label{sec:motion-retarget}

\begin{figure}
\center
\includegraphics[width=.75\columnwidth]{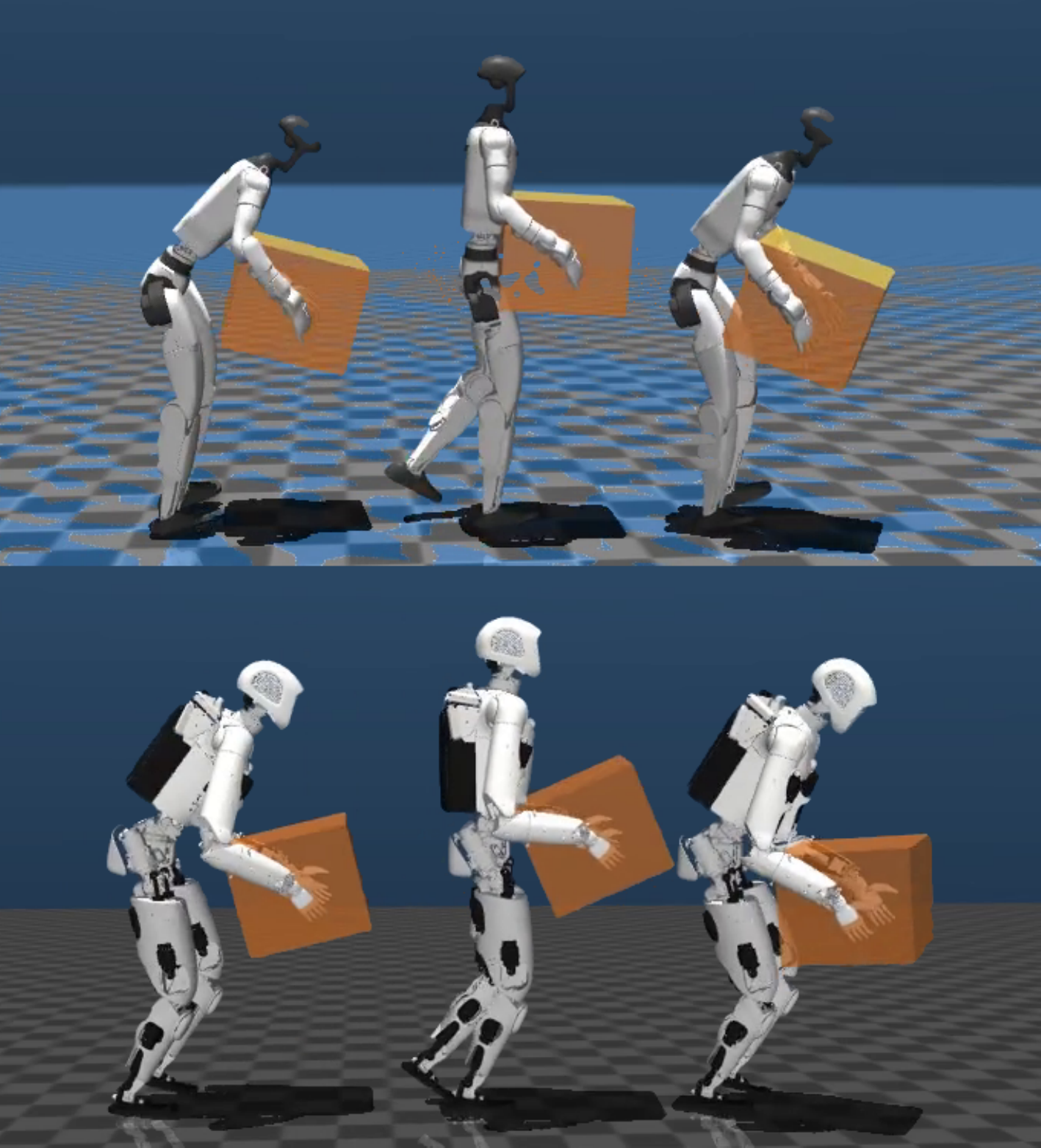}
\caption{Snapshots of retargeting sequence including a box lift, walking, and placement with Unitree G1 (top) and \secondrobotname{} (bottom).}
\label{fig:retargeting}
\end{figure}

In this section, we highlight the approach's benefit for motion retargeting loco-manipulation data involving a payload. The solver optimizes the coupled model (robot+payload), rather than the robot in isolation. Later on, we show how the method faithfully tracks the human motion while producing dynamically feasible robot-payload trajectories. 

\subsection{MPC for Motion Retargeting}
\label{sec:mr-pipeline}

Using receding horizon optimization for retargeting requires assembling three ingredients: a robot-scale kinematic reference derived from the human demonstration, a payload prior that couples the object to the robot, and a set of tracking costs that tell the optimizer what to follow.

We first employ the scaling approach of General Motion Retargeting (GMR)~\cite{gmr2025} to convert the human motion data into a robot-scale kinematic target trajectory (scaling only, no IK). The object is then introduced into the dynamic optimization as a model with an assigned mass and two fixed grip frames on opposite faces of the box where the hands make contact.

Given the reference and the payload prior, our formulation tracks the motion through two families of costs. Foot placement is tracked by per-frame $SE(3)$ frame costs on the ankle and sole links (chordal quadratic penalty on orientation and Euclidean quadratic penalty on position), obtained by forward kinematics of the reference trajectory, together with a foot-contact schedule. The upper body, arms, and hands, that is, the entire lift and grasp, are tracked by an interaction-mesh cost~\cite{ho2010spatial} that reproduces the relative arrangement of a set of body landmarks around the object.

Our optimization can then be run in either of two modes on this common front end. The kinematic pass (CAFE-kin) tracks the references with temporal-smoothness and posture regularization but models no dynamics: it enforces no ground reaction forces and no contact forces. 
The dynamic pass (CAFE-dyn) performs a full whole-body solve while retaining the full-body kinematics and grasp constraint. It additionally enforces ground-reaction-force constraints, unilateral contact, and inverse-dynamics consistency on the six unactuated floating-base equations, making the planned ground contacts dynamically feasible by construction. The ground contact schedule can be inferred from the human motion or manually specified, and supports being updated during runtime.
The two modes share the same reference, payload prior, and costs, differing only in whether the dynamics are enforced. 

In both modes the problem is solved in receding horizon. For the dynamic pass, the optimizer repeatedly plans over a $0.6$~s look-ahead, applies the leading $120$~ms, and re-solves as the horizon slides forward, so tracking is continuously re-optimized against the current state.

\subsection{Experiment Setup}
\label{sec:mr-setup}

We evaluate on the Unitree G1~\cite{unitreeg1}, a $29$-DoF humanoid that is a common baseline for motion retargeting in the literature. The method is not specific to this platform and also works on humanoids of different DoF and size, such as the \secondrobotname{}~\cite{apollo2} (Fig.~\ref{fig:retargeting}). Our evaluation tasks involve two-hand large-box lifts drawn from the OMOMO dataset~\cite{li2023omomo}. OMOMO is well suited to this study because it pairs full-body human motion with the six-DoF trajectory of the manipulated object, so the payload is present in the source data rather than assumed. We report averaged results on the payload-carrying time windows from three clips: \texttt{sub3\_largebox\_003}, \texttt{sub5\_plasticbox\_029}, and \texttt{sub5\_plasticbox\_043}. The payload is assigned a mass of $5$~kg (unless otherwise stated), the box dimension is inferred from the scaled-down hand span, and the grasp frames are manually determined. Because the methods produce different frame counts, each trajectory is resampled onto a common normalized-time grid of $N = 120$ frames over the carry window.

We compare three retargets of this same clip onto the G1:
\begin{itemize}
    \item \textbf{OmniRetarget}~\cite{2025omniretarget}: a state-of-the-art kinematic retargeter based on interaction-mesh, Laplacian-deformation inverse kinematics. It  treats points sampled on the object surface as mesh anchors, and it tracks the measured object trajectory directly.
    \item \textbf{CAFE-kin}: the kinematic pass of the pipeline of Section~\ref{sec:mr-pipeline}.
    \item \textbf{CAFE-dyn}: the dynamic pass of the same pipeline.
\end{itemize}

\subsection{Comparison}
\label{sec:mr-eval}

\paragraph{CAFE retargeting tracks the human motion while producing smooth joint trajectories}
Table~\ref{tab:mr-c1} collects the retargeting performance results on the carry window. The first row reports the Mean Per-Joint Position Error (MPJPE): the average distance between the retargeted robot's joints and the (scaled) human reference joints, as a fraction of robot height. The second row shows how CAFE-dyn's consideration of physical feasibility produces the smoothest motion at $1.87$~rad/s$^2$, followed by CAFE-kin at $2.19$, and OmniRetarget at $3.76$. On average, the more challenging dynamic pass completes within 42.3 ms with 2.3 SQP iterations, giving an average computation time  of 0.386 s per second of human target motion.

\begin{table}[t]
\vspace{2mm}
\centering
\caption{Motion quality metrics}
\label{tab:mr-c1}
\begin{tabular}{lccc}
\hline
Metric & OmniRetarget & CAFE-kin & CAFE-dyn \\
\hline
MPJPE (\% robot height)        & 5.4  & 5.9  & 5.7  \\
Mean abs joint accel.\ (rad/s$^2$)      & 3.76  & 2.19  & 1.87  \\
Max ground penetration (cm)        & 0.0  & 0.01  & 0.0  \\
\hline
\end{tabular}
\end{table}

\paragraph{Grasp preservation}

To mimic a potential deployment case where the geometry of the payload cannot be scaled, we consider an additional retargeting task with the unscaled box. When carried, this requires a hand-to-hand distance of 0.386 m.
Table~\ref{tab:mr-grasp} reports the hand-to-hand distance (mean and standard deviation) against the human reference. CAFE reproduces the human grasp span exactly ($38.6$~cm) with zero variation, because the rigid grasp constraint fixes it to the measured span. OmniRetarget places no constraint on the grasp contact, so its span falls $3.4$~cm short and is $3.6\times$ more variable (standard deviation $2.9$ versus $0.8$~cm).

\begin{table}[t]
\centering
\caption{Hand-to-hand distance (mean $\pm$ standard deviation). Low standard deviation indicates a steady grasp; the mean from the human data is the target.}
\label{tab:mr-grasp}
\begin{tabular}{lc}
\hline
Method & Hand-to-hand  Distances (cm) \\
\hline
Human (reference) & $38.6 \pm 0.8$ \\
OmniRetarget      & $35.2 \pm 2.9$ \\
CAFE-kin          & $\mathbf{38.6 \pm 0.0}$ \\
CAFE-dyn          & $\mathbf{38.6 \pm 0.0}$ \\
\hline
\end{tabular}
\end{table}

\paragraph{Arm-torque feasibility}
Because the arms carry no ground contact, the joint torques required to move them under the payload follow from contactless inverse dynamics, independent of any foot-contact model. For each frame we form the configuration, velocity, and acceleration, attach the box mass at the hands, and compute the required joint torques, comparing the shoulder and elbow demand against the G1 motor limits. Table~\ref{tab:mr-torque} reports the worst-case ratio of required torque to limit, where a value above one is infeasible.

\begin{table}[t]
\vspace{2mm}
\centering
\caption{Worst-case shoulder/elbow torque as a fraction of the G1 motor limit with a $5$~kg payload. Normalized torque values  $>1.0$ are infeasible.}
\label{tab:mr-torque}
\begin{tabular}{l|ccc}
\hline
 & static & full & full \\
 & only & (with box) & (no box) \\
\hline
OmniRetarget & 0.47 & {\color{red} \textbf{1.16}} & 0.51 \\
CAFE-kin     & 0.45 & 0.5 & 0.19 \\
CAFE-dyn     & 0.43 & 0.49 & 0.19 \\
\hline
\end{tabular}
\end{table}

Under the full motion with the payload, OmniRetarget's shoulder torque exceeds the G1 limit by a factor of $1.16$, while both CAFE passes stay within limits at $0.5$ and $0.49$.

\paragraph{Foot-force feasibility}
This test checks whether each motion can be supported by its foot contacts alone. Since OmniRetarget outputs only configurations, we compute the whole-body centroidal momentum from finite-difference velocities for all methods and differentiate it (smoothed) to obtain the required net contact wrench. For each double-support frame, we test whether this wrench can be distributed to forces at the foot corners. Table~\ref{tab:mr-grf} reports the fraction of infeasible frames as the box mass increases from $0$ to $10$~kg (CAFE-dyn re-solved per mass). OmniRetarget is infeasible on 27.4\% of frames even without payload. CAFE-kin, being mass-blind, rises from 2\% at $2$~kg to 46\% at $10$~kg. CAFE-dyn stays feasible up to $5$~kg. From $8$~kg (about 24\% of the robot's mass) it shows small violations. These violations are small and remain within the solver's constraint-satisfaction tolerance. These occur only during pick-up and put-down, when the robot crouches with the box low and held about $35$~cm in front of the feet. This posture comes from the human demonstration, in which the box was light.

\begin{table}[t]
\vspace{-3mm}
\centering
\caption{Fraction of double-support frames with an infeasible foot-force distribution versus box mass. CAFE-dyn is re-solved at each mass.}
\label{tab:mr-grf}
\begin{tabular}{lccccc}
\hline
Box mass (kg) & 0 & 2 & 5 & 8 & 10 \\
\hline
OmniRetarget & 27.4\% & 59.3\% & 68.5\% & 77.6\% & 80.9\% \\
CAFE-kin     & {\color{green}\textbf{0\%}}  & 2\% & 2.6\%  & 17.9\%  & 46.4\%  \\
CAFE-dyn     & {\color{green}\textbf{0\%}} & {\color{green}\textbf{0\%}} & {\color{green}\textbf{0\%}} & 8.3\% & 18.9\% \\
\hline
\end{tabular}
\end{table}

\section{Conclusion}

We presented a payload-aware dynamic whole-body optimization pipeline for humanoid heavy lifting. We modeled the manipulated object as an explicit second body coupled to the
robot through the grasp, rather than lumping it into the robot as added mass or treating
it as an external disturbance, and derived closed-form analytical derivatives. Two simulation studies substantiate the approach. In the
dynamic barbell lift (Section~\ref{sec:dynamic-lifting}), an ablation that changes only
the payload model shows that explicit payload awareness is what keeps the contact forces in the
friction cone and respects the joint-torque limits, while the
payload-approximate and payload-unaware controllers fail shortly after the load engages.
Crucially, this awareness comes at only a modest runtime cost: the coupled robot-payload model solves in about $54$~ms, roughly 20-30\% more than the reduced models while remaining solvable at speeds suitable for real-time control. The difference that decides success is therefore one of modeling, not of compute. In the motion-retargeting study (Section~\ref{sec:motion-retarget}), the same
formulation transfers human loco-manipulation demonstrations onto a humanoid and, when the
dynamics are enforced, keeps the retargeted motion dynamically feasible across payload
masses where kinematic retargeters do not.

The present results are in simulation. The natural next step is hardware deployment on the
\robotname{} humanoid, closing the loop with the whole-body QP controller under real sensing and
actuation. Further directions include heavier and asymmetric payloads, richer manipulation
tasks beyond the barbell lift, and online estimation of unknown payload properties \cite{foster2024physically} so that
the explicit model can be identified rather than assumed.

\ifanon\else
\section*{Acknowledgments}
This work was supported in part under NSF award CMMI-2220924 with a subaward to the University of Notre Dame. Claude Code was used for controller tuning, while Claude and ChatGPT were employed for editing and formatting.
\fi

\balance
\bibliographystyle{IEEEtran}
\bibliography{bib}

\end{document}